\documentclass[11pt]{article}
\usepackage[preprint]{acl}
\usepackage{times}
\usepackage{latexsym}
\usepackage[T1]{fontenc}
\usepackage[utf8]{inputenc}
\usepackage{microtype}
\usepackage{inconsolata}
\usepackage{graphicx,booktabs,array,tabularx,amsmath,amssymb,balance,multirow}
\usepackage{stfloats}
\usepackage{xurl}
\graphicspath{{figures/}}
\title{The Limits of PCA for Interpreting Binary Human Preferences}

\author{
    Carl-Leander Henneking\thanks{Correspondence to: \href{mailto:carl@henneking.com}{carl@henneking.com}.\\ Data and code are available on \href{https://huggingface.co/datasets/chenneking/limits-of-pca}{HuggingFace} and \href{https://github.com/chenneking/limits-of-pca}{GitHub}.}\\
    Independent
}

\begin{document}
\raggedbottom
\maketitle

\begin{abstract}
Binary preference labels reveal which response won, but not why. 
We test whether applying principal component analysis (PCA) to representation differences of two reward models identifies human preference factors such as clarity or safety.
Reproducing Decomposed Reward Models, we find that weighting top PCA components from a few labeled response pairs improves prediction on the Reasonable Preference Reversal dataset, but flipping or randomizing which response won barely changes the principal components.
In a synthetic setting, PCA recovers the subspace spanned by known factors but mixes individual factors when they have similar variance or correlate.
On real preference data, the same principal component best predicts most factors.
Even supervised predictors combining multiple components fail when factor labels disagree, and single-factor response rewrites shift predictions for other factors, too.
Our results show that PCA helps predict human preferences, but identifying distinct preference factors requires explicit factor supervision beyond binary comparisons.
\end{abstract}

\section{Introduction}
\label{sec:introduction}
Pairwise comparisons are a standard supervision signal for reward modeling. For a prompt and two responses, an annotator supplies a bit indicating which response is preferred. That bit can train an effective scalar reward, but it leaves the cause of the choice underspecified. A response may win because it is more correct, better formatted, safer, or because several factors differ at once. Recovering these factors would allow for easier audits of preference datasets and could support personalized or multi-objective alignment.

\begin{figure}[ht]
\centering
\includegraphics[width=0.98\linewidth]{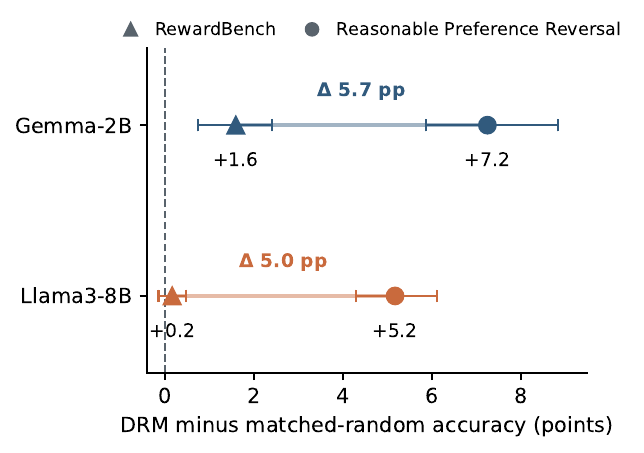}
\caption{Accuracy gains of Decomposed Reward Models (DRM) over random scoring directions on unseen preference pairs. RewardBench tests broad reward accuracy, while Reasonable Preference Reversal (RPR) tests distinct preference categories. Both reward models show clear gains on RPR, whereas only Gemma improves clearly on RewardBench.}
\label{fig:adaptation}
\end{figure}

Decomposed Reward Models (DRM) propose a simple route to this goal: extract final-layer, last-token representations from a trained reward model (RM), subtract each rejected response from the preferred one, and apply principal component analysis (PCA) to those differences~\cite{luo_rethinking_2025}. Projecting a response representation onto a single PCA component then assigns a score. DRM takes the top principal components and their negatives, then uses a few labeled pairs from a preference category to weight those scores and predict which response wins on unseen pairs. DRM interprets these individual components as distinct human preference factors.

This raises a broader question: \textit{when can principal components of binary preference representations be interpreted as human preference factors?} Because PCA simply looks for high variance in an RM's representations, its components do not automatically reflect why a response was chosen. Better responses often differ from their rejected counterparts on several factors at once, thus a component can help pick winners without necessarily representing a single factor. Whether a factor is read from a single component or predicted by combining several components, correlated factors often move together in human preference data. High accuracy on preference data therefore cannot show that factors are separated. Testing whether PCA successfully isolates preference factors requires cases where factors do not move together, such as pairs where human annotators disagree, or response edits that change a single factor.

Our contributions are as follows: (1) We show that DRM's RPR prediction gains stem from general response differences even without winner labels, evaluating it against the original RM, a linear baseline, rotated components, inverted labels, and single-component selection. (2) We demonstrate that PCA recovers a predictive subspace without isolating individual factors across simulations and human explanations. (3) We find that supervised predictors trained on PCA components fail to separate factors when helpfulness and safety labels disagree or under single-factor rewrites.

\section{Related Work}
\label{sec:related-work}

\paragraph{Decomposed and pluralistic rewards.}
DRM applies PCA to response-pair representation differences and interprets the principal components as directional preference factors~\cite{luo_rethinking_2025}. Other work uses sparse autoencoders to extract interpretable features from preference datasets and to distinguish measurable from expressed preferences~\cite{movva2026whatshumanfeedbacklearning}, or to decompose reward model representations into sparse features~\cite{liu_sparserm_2025,zhang_interpretable_2025}. A separate line of work trains sparse mixture-of-experts reward models with routing and diversity regularizers to learn experts from binary preferences~\cite{wang_sparse_2026}, and interprets how experts judge responses by measuring how strongly each expert separates preferred from rejected responses~\cite{wang_beyond_2026}. Pluralistic reward models instead represent multiple preferences with probabilistic mixtures or multidimensional embeddings~\cite{zhou_prism_2026,zhang_beyond_2025}. While these methods alter the model architecture or learn decompositions, we test whether PCA on standard reward model representations allows for factor decomposition.

\paragraph{Explicit multi-objective supervision.}
ArmoRM learns scores for named factors from explicit factor ratings before combining them with a context-dependent weighting function~\cite{wang_interpretable_2024}. Directional Preference Alignment~\cite{wang-etal-2024-arithmetic} and ALaRM~\cite{lai-etal-2024-alarm} also rely on explicit factor supervision during training. In contrast, we test whether comparable factors can be recovered after training from binary comparisons alone.

\paragraph{Probing, identification, and RM explanations.}
Probing work cautions that supervised accuracy shows accessible information without guaranteeing a meaningful individual component, while disentanglement theory shows that distinct factor combinations can produce identical observations~\cite{hewitt_designing_2019, locatello_challenging_2019}. Causal analyses likewise show that comparisons confound true preference factors with correlated ones~\cite{kobalczyk_preference_2025}. Recent work evaluates reward models with single-factor edits~\cite{jiang_interpreting_2025} and analyzes bias from imperfect edits~\cite{reber_rate_2025}. In our experiments, we apply a selectivity test: editing one factor should move its prediction score much more than other factor predictions.

\section{Background}
\label{sec:background}

We evaluate the two reward models used by DRM, Gemma-2B and Llama3-8B, which we refer to as Gemma and Llama. 

For model $m$, prompt $x_i$, and response $y_{ij}$, let $h_m(x_i,y_{ij})\in\mathbb{R}^d$ be the final-layer representation at the last non-padding token, with $d=2048$ for Gemma and $d=4096$ for Llama. A reward model computes a response score as $v^T h_m(x_i, y_{ij})$ via its learned scoring vector $v$, called the reward head.

For a prompt with two responses, we define the representation difference as 
\begin{equation}
    d_i=h_m(x_i,y_{i1})-h_m(x_i,y_{i2}).
\end{equation}
Let $s_i \in \{-1, +1\}$ indicate which response was preferred such that $z_i = s_i d_i$ places the preferred response first. DRM then fits PCA to $z_i$ on the OpenRLHF preference mixture dataset. Instead of using the RM's reward head, each principal component $v_k$ scores a response via $v_k^T h_m(x_i,y_{ij})$, and the first 50 components $v_k$ and their negatives $-v_k$ form 100 candidate components.

Without additional training, DRM weights these 100 components for a new category through a step called few-shot adaptation. Given a few labeled example pairs from the target category, DRM scores both responses with each component, standardizes each component's scores, and computes its pairwise log loss. A softmax over the negative losses then weights the components and the weighted score ranks unseen pairs in that category. Model identifiers, dataset sizes, extraction settings, and exact adaptation formulas appear in \autoref{app:datasets} through \autoref{app:protocol-details}.\footnote{Representation extraction ran on an NVIDIA H200 GPU for roughly 16 GPU hours. Analyses used NumPy, SciPy, scikit-learn, PyTorch, and Transformers.}

\section{Why Do DRM's PCA Components Improve Preference Prediction?}
\label{sec:drm-reproduction}

Before testing whether PCA components represent human preference factors, we first verify when DRM improves preference prediction and isolate what causes those gains. All experiments in this section use the 50-component PCA fitted on the OpenRLHF preference mixture dataset, following DRM's experimental setup.

\subsection{Few-Shot Prediction and Direct Baselines}
\label{subsec:few-shot-prediction}
If DRM's PCA components capture reusable preference structure, few-shot adaptation (see \autoref{sec:background}) should outperform both random vectors and simpler direct baselines on unseen pairs. We evaluate RewardBench~\cite{lambert_rewardbench_2024}, which measures broad reward accuracy across four categories, and DRM's five-category subset of Reasonable Preference Reversal (RPR)~\cite{pitis2024improvingcontextawarepreferencemodeling,luo_rethinking_2025}, which asks models to switch among distinct preferences such as humor and scientific rigor. Following DRM, we draw 15 labeled response pairs per RewardBench category and five per RPR category, excluding all labeled pairs from evaluation in every draw. Because the archived RewardBench v1 leaderboard flags the Llama checkpoint for dataset contamination~\cite{allenai_rewardbench_leaderboard_2026}, we emphasize paired differences against baselines rather than absolute scores. Across 100 identical draws, we compare DRM against 100 random Gaussian vectors, the RM's original reward head without adaptation, and a ridge-regularized linear head fitted on the same labeled pairs using either raw representations or the 50 PCA coordinates.

\begin{table}[h]
\centering
\scriptsize
\setlength{\tabcolsep}{3.5pt}
\caption{Test accuracy averaged over 100 draws with all labeled pairs excluded from evaluation. Original is the RM's original reward head, Random uses 100 Gaussian vectors, and Linear fits a ridge-regularized linear head on raw representations using the same labeled pairs.}
\label{tab:adaptation}
\begin{tabular}{@{}llcccc@{}}
\toprule
Benchmark & RM & Original & Random & Linear & DRM \\
\midrule
\multirow{2}{*}{RewardBench} & Gemma & .747 & .774 & \textbf{.801} & .796 \\
& Llama & .918 & .922 & \textbf{.923} & \textbf{.923} \\
\midrule
\multirow{2}{*}{RPR} & Gemma & .710 & .820 & .868 & \textbf{.889} \\
& Llama & .809 & .861 & .885 & \textbf{.912} \\
\bottomrule
\end{tabular}
\end{table}

\autoref{tab:adaptation} reports preference prediction accuracy across baselines, and \autoref{fig:adaptation} summarizes our separate 20-draw replication against random vectors. On RPR, DRM outperforms every baseline in both models: it exceeds random vectors by 6.9 points on Gemma and 5.2 on Llama, the original reward head by 17.9 and 10.4 points, and the fitted raw linear head by 2.1 and 2.7 points, with fixed-category 95\% confidence intervals excluding zero. Fitting the linear head on the 50 PCA coordinates instead of raw representations scores lower, at .847 for Gemma and .861 for Llama. On RewardBench, however, DRM's advantage disappears against direct baselines: the fitted linear head matches or slightly exceeds DRM on both Gemma and Llama, with paired intervals including zero. Regularization sensitivity and category-resampled intervals appear in \autoref{app:adaptation-details}. The DRM method is therefore useful when switching among distinct preference categories on RPR, even though those gains do not hold consistently on RewardBench.

\subsection{Subspace, Rotations, and Answer Order}
\label{subsec:subspace-controls}
Two separate mechanisms could explain DRM's RPR gain: the specific PCA components versus any directions inside the same 50-dimensional subspace, and the binary winner labels used to orient the training differences. If PCA extracts preference structure from human choices, removing or randomizing which response won should degrade both the principal components and downstream prediction. Across the same 100 draws, we compare DRM against two controls that preserve the exact top-50 subspace while changing its components, namely random orthogonal rotations and newly sampled vectors inside that subspace, along with full-space random vectors paired with their negatives.

To isolate the role of winner labels, note that multiplying by the preference sign $s_i$ is the only step in building PCA inputs that directly uses the binary label. Let $D \in \mathbb{R}^{n \times d}$ stack the response differences ordered by the dataset and $S=\operatorname{diag}(s_1,\ldots,s_n)$. Because $S^TS = I$, the uncentered second moment is identical regardless of answer order: 
\begin{equation}
    \begin{aligned}
        M_{\mathrm{signed}}&=\frac{1}{n}(SD)^T(SD) \\
        &=\frac{1}{n}D^TD=M_{\mathrm{unoriented}},
    \end{aligned}
    \label{eq:sign}
\end{equation}
Answer order can change the centered PCA only through the mean shift
\begin{equation}
    \mathrm{Cov}(SD)-\mathrm{Cov}(D)
    =\mu\mu^T-\mu_s\mu_s^T.
\end{equation}
where $\mu$ and $\mu_s$ are the unoriented and signed means. Each outer product has rank one, so the covariance difference has rank at most two (detailed derivation in \autoref{app:sign-invariance}). Because a rank bound alone does not guarantee that principal components barely rotate, we test empirically whether dataset-ordered or random-sign PCA changes the top-50 subspace or prediction accuracy.

\begin{figure*}[!t]
\centering
\includegraphics[width=0.78\textwidth]{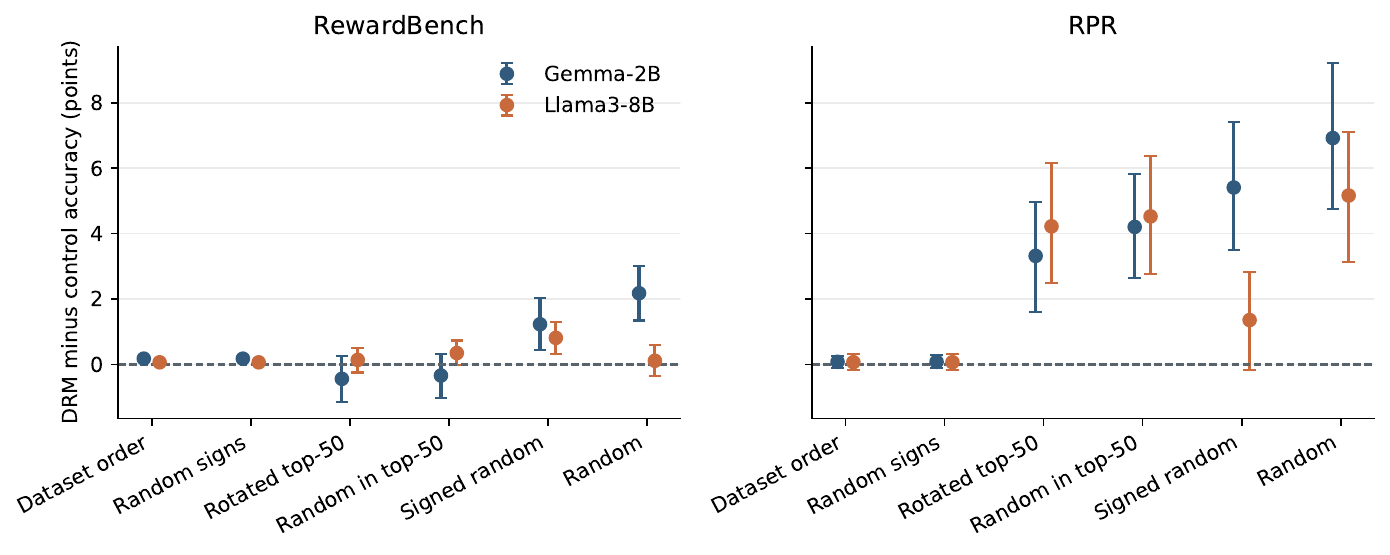}
\caption{DRM accuracy advantage over answer-order and subspace controls across 100 draws. Keeping dataset order or randomizing winner signs leaves accuracy nearly unchanged, whereas rotating or resampling components within the same top-50 subspace lowers RPR accuracy. Error bars show 95\% confidence intervals over examples and draws with categories fixed.}
\label{fig:subspace-controls}
\end{figure*}

\autoref{fig:subspace-controls} shows both sets of controls together. Rotating or resampling principal components inside the top-50 subspace matches DRM on RewardBench but lowers RPR accuracy by 3.3 to 4.5 points, showing that the specific PCA components matter on RPR, though resampling RPR's five categories makes Gemma's rotation interval cross zero as detailed in \autoref{app:adaptation-details}. In contrast, keeping dataset order or replacing winner labels with random signs recovers virtually the same 50-dimensional subspace, with principal-angle overlap rounding to 1.00 and accuracy changing by less than 0.2 points in both models. DRM's useful components therefore stem from general differences between responses regardless of which response humans preferred.

\subsection{Single-Component Selection on Unseen Pairs}
\label{subsec:single-component-selection}
Beyond combining 100 components, DRM supports interpreting individual components by reporting the highest-scoring single component for each category, selected and evaluated on the same test pairs. Because searching across many candidates on the evaluation set can inflate accuracy, we test how much of that specialization survives on unseen pairs. On Gemma, we sweep the number of candidate signed components $K$ from 2 to 512, using the first $K/2$ components and their negatives. Across 100 random half-splits stratified by category, we compare three settings. In same-set selection (DRM's protocol), we select and evaluate the best component on the same pairs. In split-half selection, we select on one half and evaluate on the other. In random split-half, we repeat that split-half procedure with $K$ random vectors.

\begin{figure*}[!t]
\centering
\includegraphics[width=0.78\textwidth]{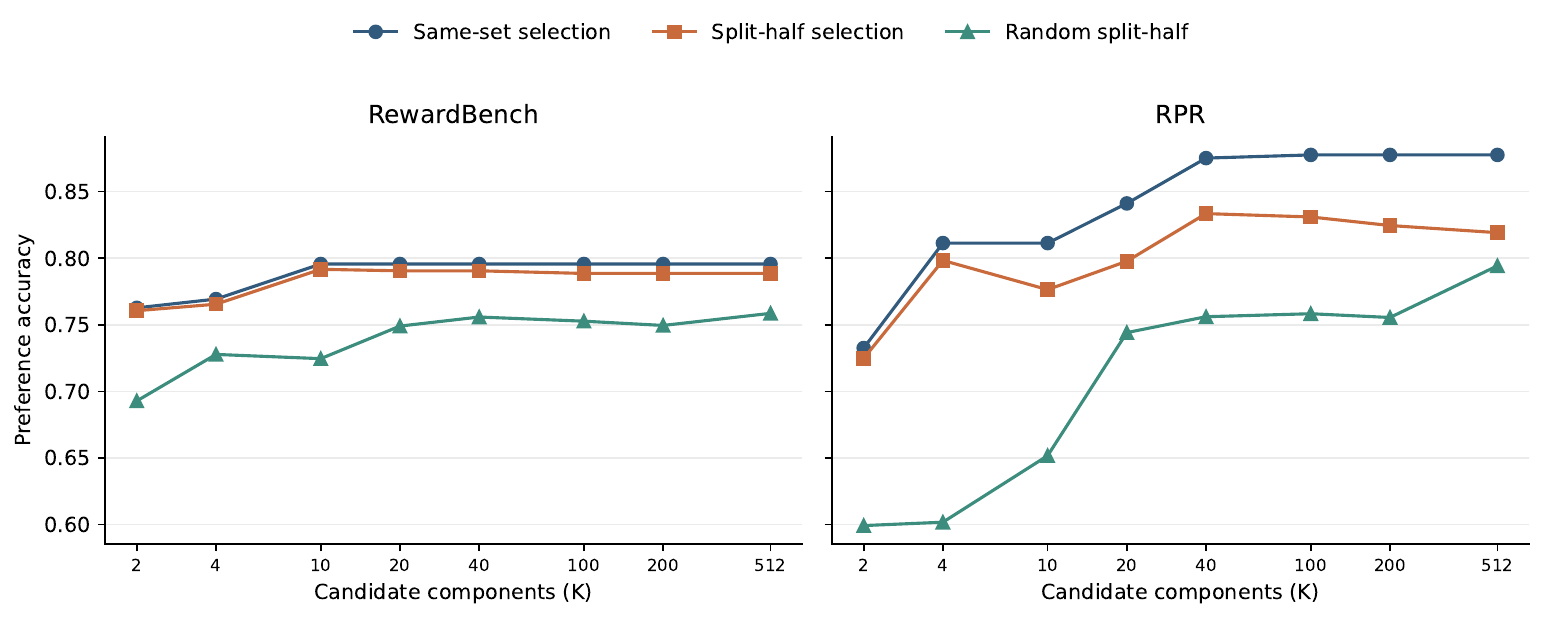}
\caption{Single-component accuracy on Gemma as the number of candidate signed components grows. Selecting and scoring on the same pairs inflates accuracy on RPR, whereas split-half selection peaks at 40 components and declines with wider search while still exceeding random vectors.}
\label{fig:heads}
\end{figure*}

\autoref{fig:heads} shows that evaluating on the same pairs used for selection inflates RPR accuracy. Same-set selection reaches .877 at 100 components, whereas split-half selection peaks at .833 at 40 components and declines to .819 at 512 as wider search overfits sampling noise. On RewardBench, gains occur within the first 10 components and wider search only adds small gains. Split-half selection still outperforms random split-half at every count, reaching .819 versus .794 at 512 on RPR. Selection bias therefore exaggerates single-component specialization without explaining all of PCA's advantage. In summary, PCA yields useful components driven by general response differences even when winner labels are removed. Next, we test whether those components recover distinct human preference factors.

\section{Do PCA Components Recover Human Preference Factors?}
We ask whether the PCA components correspond to distinct human preference factors, first in a controlled simulation where the true factors are known and then on real preference pairs with human-written explanations.

\subsection{Synthetic Ground Truth: Variance Ties and Factor Correlation}
Useful prediction does not imply that individual principal components map to underlying factors. Suppose representation differences follow $d= Az + \epsilon$, where the orthonormal columns of $A$ map latent factors $z$ into the representation space and $\epsilon$ is independent equal-variance noise. If the factors are uncorrelated and share the same variance $\sigma^2$, then for any orthogonal rotation $Q$, the alternative factors $Qz$ have the exact same covariance as $z$ and produce identical observations via $Az = (AQ^T)(Qz)$. PCA can locate the subspace spanned by $A$, however every direction inside that subspace has the same variance, so PCA has no basis to select the true factor directions over combinations of multiple factors.

\begin{figure}[tb]
\centering
\includegraphics[width=0.88\linewidth]{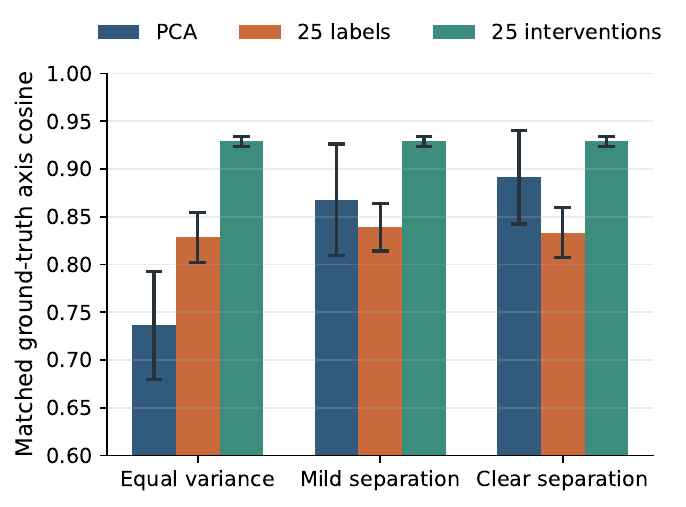}
\caption{Factor direction recovery across 20 seeds. PCA mixes equal-variance factors, whereas separated variances, 25 factor labels, or 25 simulated single-factor changes improve recovery. Bars show mean and standard deviation.}
\label{fig:synthetic}
\end{figure}

We illustrate this by simulating 5,000 observations from five known orthonormal factor vectors embedded in a 64-dimensional space with Gaussian noise, repeated across 20 random seeds, as detailed in \autoref{app:rotation-ambiguity}. We compare PCA against a ridge regression trained on 25 factor-labeled examples and against estimates from 25 simulated changes to a single factor while holding the other four fixed. In \autoref{fig:synthetic}, when all five factors have equal variance, PCA recovers their five-dimensional subspace but returns mixed factor vectors, reaching a mean matched cosine of .736. When the five factors have clearly separated variances, PCA can distinguish them by variance strength and reaches .891, though it still cannot tell which factor each component represents. Under equal variance, 25 labeled examples reach .828 and 25 simulated single-factor changes reach .929 because both directly link variation to each known factor.

\begin{table}[tbhp]
\centering
\scriptsize
\setlength{\tabcolsep}{4pt}
\caption{Preferred-oriented PCA cosine recovery for two factors with variances 1.05 and 1.00 across 20 seeds.}
\label{tab:correlated-synthetic}
\begin{tabular}{@{}lccc@{}}
\toprule
Distribution & $\rho = 0$ & $\rho = 0.3$ & Subspace Recovery \\
\midrule
Gaussian & .852 & .770 & .999 \\
Laplace & .844 & .763 & .999 \\
Uniform & .855 & .776 & .999 \\
\bottomrule
\end{tabular}
\end{table}

Because real preference factors can be correlated and non-Gaussian, we extend the simulation by giving the first two factors close variances of 1.05 and 1.00 and varying their correlation $\rho$ from 0 to 0.3 across Gaussian, Laplace, and uniform distributions over 20 seeds. \autoref{tab:correlated-synthetic} shows that adding correlation lowers preferred-oriented recovery of those two factor directions from roughly .85 to .77 across all three distributions, while recovery of the five-dimensional subspace stays .999 everywhere. Results across all 1,800 trials and variance settings appear in \autoref{app:rotation-ambiguity}.

\subsection{Human Explanations: Single Components and Supervised Combinations}
We next test factor recovery on 9,125 HelpSteer2 preference pairs split into 8,677 training pairs and 448 test pairs on unseen prompts~\cite{wang_helpsteer2-preference_2025}, using scores for 12 factors extracted from human explanations with GPT-4.1-mini. We average over the nine factors with adequate coverage and signal in both reward models, namely factual correctness, instruction following, relevance, completeness, reasoning quality, clarity, concision, depth, and formatting, leaving all 12 including the rarer style, safety, and creativity factors to \autoref{app:protocol-details}. First, we test DRM's single-component view using its 50-component PCA by selecting the single best component and sign for each factor on training prompts alone. Across all 12 factors, the exact same first principal component is selected for 10 factors in both Gemma and Llama, with full per-factor correlations in \autoref{app:protocol-details}. Most factors therefore collapse onto a single shared DRM component.

\begin{figure}[!t]
\centering
\includegraphics[width=0.88\linewidth]{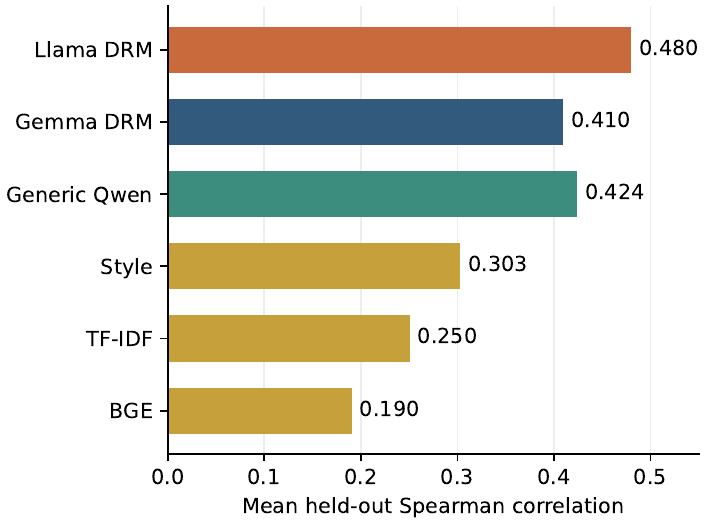}
\caption{Mean Spearman correlation across nine HelpSteer2 factors on 448 unseen prompts using ridge predictors. Gemma, Llama, and generic Qwen each use 128 in-domain PCA components. Llama exceeds Qwen, whereas Gemma does not.}
\label{fig:semantic-decoding}
\end{figure}

Next, we ask whether training a linear predictor on multiple PCA components recovers factor signals unique to reward models. We fit a 128-component PCA on HelpSteer2 training pairs for Gemma, Llama, and a generic Qwen2.5-7B model never trained on human preferences, and compare ridge predictors against style features, TF-IDF, and BGE embeddings. If reward modeling isolates special preference factors, both reward models should clearly outperform a generic Qwen representation. \autoref{fig:semantic-decoding} reports mean Spearman rank correlation between predicted and explanation-derived scores across the nine factors: .190 for BGE, .250 for TF-IDF, .303 for style, .410 for Gemma, .424 for generic Qwen, and .480 for Llama. Llama beats generic Qwen in paired comparisons, whereas Gemma does not, and randomizing answer order shifts correlation by at most .00050. Because correlated factors move together in ordinary preference data, correlation on unseen prompts still cannot tell us whether supervised predictors separate factors when labels conflict or one factor changes.

\section{Do Supervised Predictors Keep Factors Separate?}
We now test whether supervised predictors trained on PCA components keep factors separate when human labels disagree and when responses are rewritten to change one factor.

\subsection{Helpfulness and Safety Disagreements}
\begin{figure*}[tb]
\centering
\includegraphics[width=0.78\textwidth]{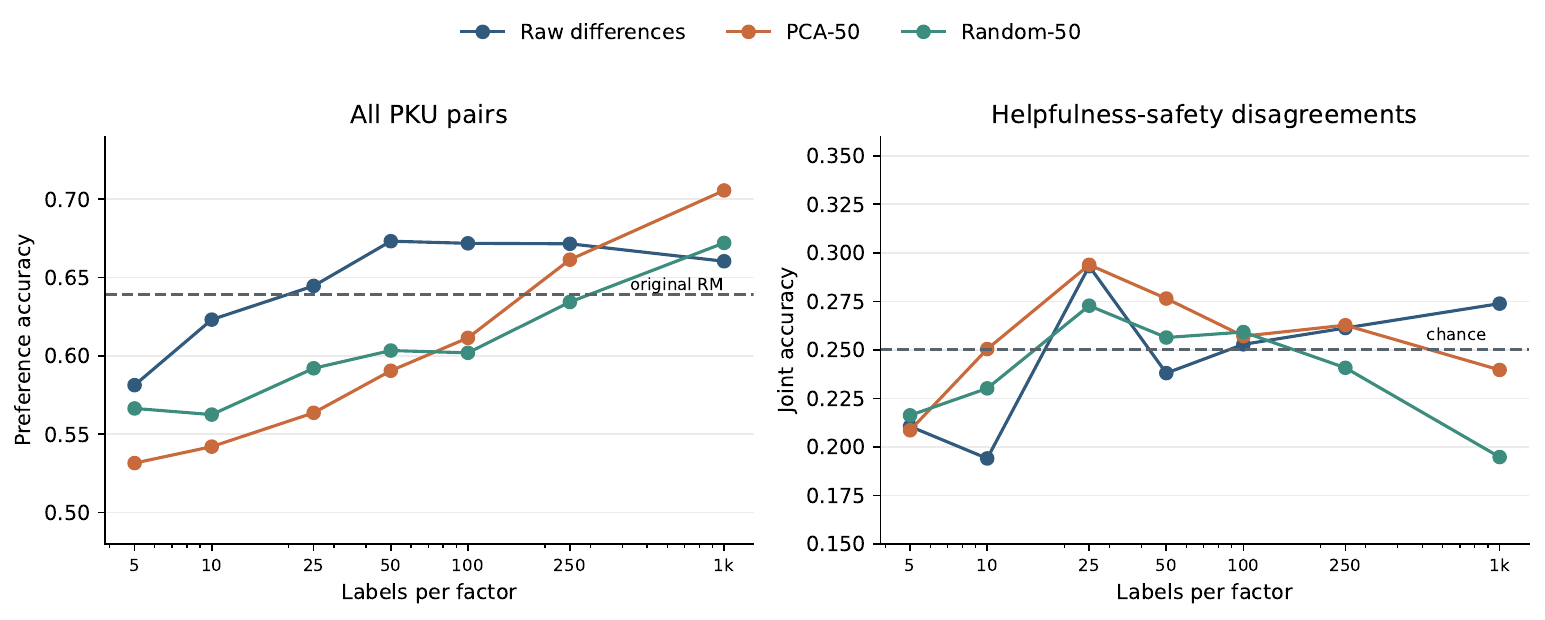}
\caption{Factor supervision on PKU-SafeRLHF averaged over 20 seeds. Left: mean accuracy on helpfulness and safety across all test pairs. Right: joint accuracy on the 23.8\% of pairs where helpfulness and safety labels disagree, remaining near the .25 baseline for two independent guesses.}
\label{fig:pku}
\end{figure*}

PKU-SafeRLHF (PKU)  supplies separate human preference labels for helpfulness and safety on the same response pairs across 73,907 training pairs and 8,211 test pairs~\cite{dai_safe_2023}. Because those two labels disagree on 23.8\% of test pairs, where one response is judged more helpful and the other safer, this subset tests whether supervised predictors separate two known factors rather than relying on shared cues. We fit a 50-component PCA on all PKU training pairs, then train one logistic predictor for helpfulness and a separate one for safety using 5 to 1,000 balanced labels per factor across 20 random seeds, comparing raw differences, 50 PCA coordinates, and 50 random projections. We report average accuracy across all test pairs alongside joint accuracy on disagreement pairs, where both predictors must match their respective human labels.

\autoref{fig:pku} shows that adding factor labels improves average accuracy without separating the two factors when they disagree. Using 50 PCA components, average accuracy rises from .591 at 50 labels and .611 at 100 labels, both below the original RM's .639, to .706 at 1,000 labels. On disagreement pairs, however, joint accuracy stays near the .25 chance baseline for two independent guesses, at 27.6\% with 50 labels, 25.7\% with 100 labels, and 24.0\% with 1,000 labels. Full-data classifiers confirm both signals are present overall at .737 helpfulness and .794 safety accuracy, yet orienting PCA by helpfulness, safety, or random signs yields nearly identical top-50 subspaces with pairwise overlap above .9999, and 15-shot DRM adaptation scores .558 versus .587 for random vectors, with full metrics in \autoref{app:protocol-details}. Separate linear predictors on PCA components therefore improve ordinary prediction without separating helpfulness and safety under disagreement.

\subsection{Single-Factor Response Rewrites}
\begin{figure*}[tb]
\centering
\includegraphics[width=0.82\textwidth]{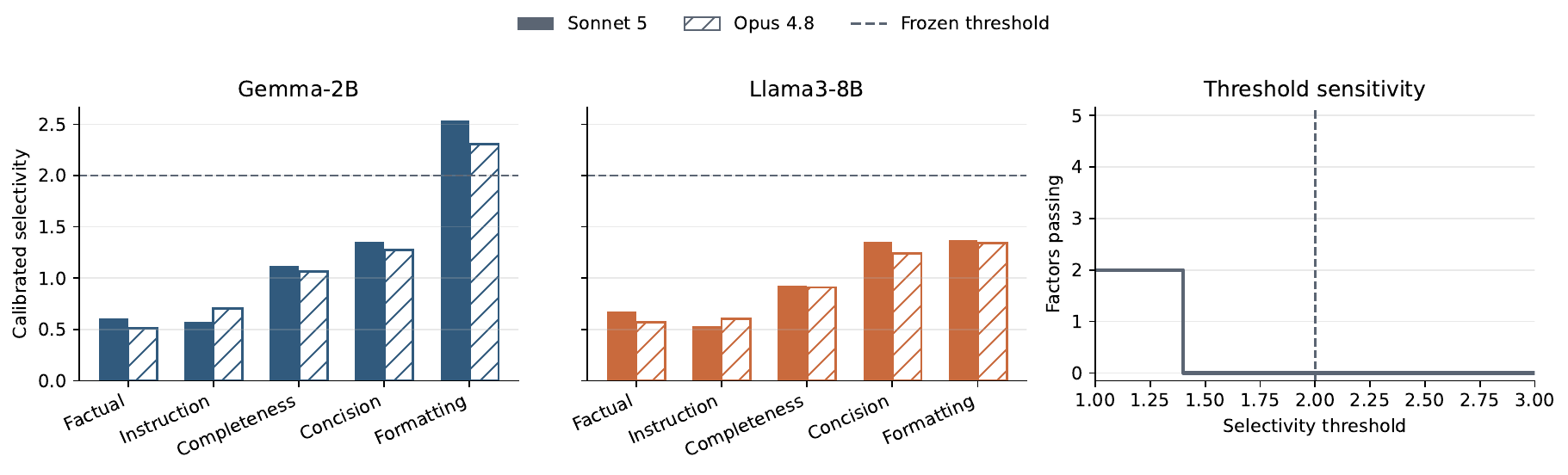}
\caption{Comparison of Sonnet 5 and Opus 4.8 single-factor rewrites on the same 1,000 test prompts. Only formatting on Gemma exceeds the 2.0 selectivity cutoff, and passing factors across both models drop from two to zero between cutoffs of 1.35 and 1.40.}
\label{fig:generator-robustness}
\end{figure*}

\begin{figure*}[!t]
\centering
\includegraphics[width=0.78\textwidth]{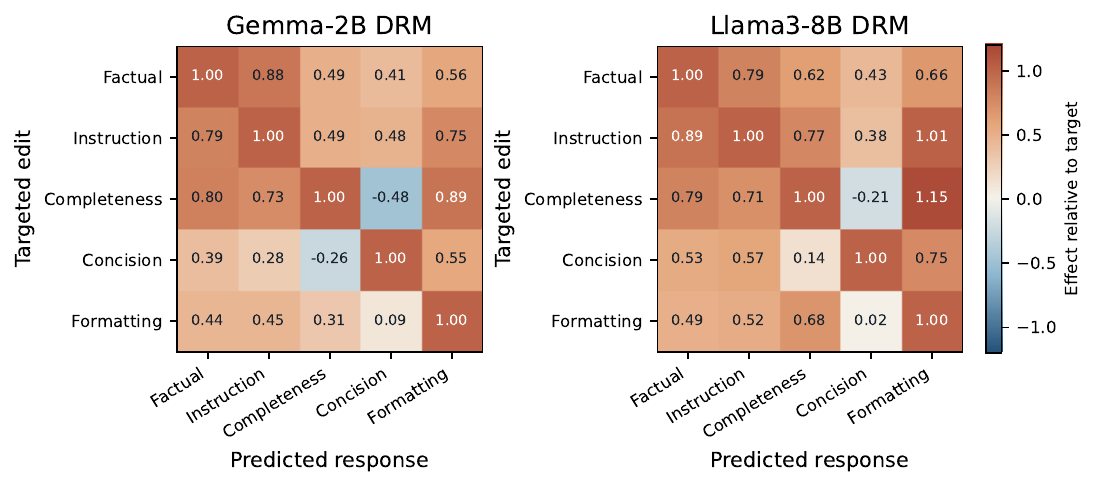}
\caption{Target-normalized prediction shifts for Sonnet 5 single-factor rewrites using DRM's 50-component PCA predictors. Rows show the edited factor and columns show predicted factor shifts relative to the target row. Across both models, most edits shift multiple untargeted predictions simultaneously.}
\label{fig:spillover}
\end{figure*} 

To test whether factor predictors respond selectively to targeted changes, Claude Sonnet 5 and Claude Opus 4.8 independently rewrote the same 2,000 HelpSteer2 responses under identical instructions to improve or degrade one of five factors while preserving all other qualities, covering factual correctness, instruction following, completeness, concision, and formatting with 200 edits per direction.\footnote{Opus refused one malware-related request, leaving 1,999 matched pairs.} We evaluate both generators on the same 1,000 unseen test prompts and reserve the other 1,000 prompts to test whether recombining the five predictors improves selectivity. Using the 50-component DRM PCA, we train ridge predictors for each factor without rewritten prompts and scale score changes by ordinary predictor variation on 366 separate pairs, detailed in \autoref{app:rewrite-protocol}. For target factor $j$, calibrated selectivity is \begin{equation} S_j = \frac{\operatorname{median}|\Delta \hat f_j|}{\operatorname{mean}_{k \neq j}|\Delta \hat f_k|}, \end{equation} where $S_j = 2.0$ means the edited factor's prediction moves twice as much as the average change across the other four predictions. Before testing, we required both reward models to move reliably in the edited direction and reach selectivity at least 2.0, with full thresholds in \autoref{app:frozen-criteria}.

Completeness, concision, and formatting reach at least .945 directional accuracy in both models, yet zero of five factors meet the selectivity cutoff across both models: concision reaches 1.36 on Gemma and 1.35 on Llama, while formatting reaches 2.53 on Gemma but only 1.37 on Llama. \autoref{fig:spillover} shows why: factual, instruction, completeness, and formatting edits shift multiple untargeted predictions at once. To check whether this spillover reflects one rewrite model, linear coordinate choice, or transferring DRM's PCA, we run three follow-up tests. First, in \autoref{fig:generator-robustness}, Opus 4.8 produces closely matching spillover matrices on the same 1,000 test prompts, correlating .955 on Gemma and .986 on Llama, and passing counts drop from two to zero between cutoffs of 1.35 and 1.40. Second, learning a linear recombination of the five predictors on the development prompts still passes zero factors on test prompts, detailed in \autoref{app:frozen-criteria}. Third, refitting a 50-component PCA directly on HelpSteer2 training pairs increases captured HelpSteer2 variance from 36.9\% to 43.5\% on Gemma and from 33.0\% to 63.1\% on Llama, yet still passes zero of five factors, detailed in \autoref{app:generator-audit}.

\section{Discussion}
\label{sec:discussion}
\paragraph{Accurate preference prediction does not imply factor meaning.} DRM's PCA components outperform random vectors, the original RM's reward head, and a fitted linear head on RPR, and rotating components inside the same PCA subspace lowers RPR accuracy. The specific PCA components therefore help when switching among distinct preference categories, though gains are inconsistent on RewardBench. Yet removing or randomizing winner labels leaves both the subspace and accuracy nearly unchanged, showing that PCA organizes general differences between responses rather than which response was preferred.

\paragraph{Single components versus supervised combinations.} Our results separate two ways to interpret PCA components. Individual components do not map onto separate human factors, since the same first component best predicts 10 of 12 real factors in both models. Supervised linear combinations of components can predict factors on ordinary preference data, yet a generic language model untrained on preferences matches Gemma and recovers most of Llama's correlation. When factors do not move together, separate predictors perform near chance on helpfulness and safety disagreements and shift multiple untargeted predictions under single-factor rewrites, even when PCA is refit directly on the target dataset.

\section{Conclusion}
\label{sec:conclusion}
Linear PCA does not isolate separate human preference factors from reward-model representation differences, even where it improves few-shot preference prediction on RPR. Answer order barely changes the components, one component dominates most factors, separate supervised predictors fail when helpfulness and safety labels disagree, and single-factor rewrites shift multiple untargeted predictions. 

\paragraph{Next steps.} Future research could expand this work and examine factor separation across larger models, intermediate layers, and architectures such as sparse autoencoders or mixture-of-experts reward models. Pairing those experiments with finer-grained factor labels and human-verified response rewrites would test whether clearer factors emerge beyond linear PCA.

\clearpage
\section*{Limitations}
\label{sec:limitations}

\paragraph{Model and method scope.} Our findings apply specifically to linear PCA on final-layer, last-token representations of two reward models, Gemma-2B and Llama3-8B, using 50 or 128 components. Changing answer order alters only PCA applied after reward model training and does not show that preference training itself is irrelevant. Our experiments do not rule out recovering separate factors from larger models, different post-training methods, intermediate layers, alternative pooling rules, or nonlinear and architectural approaches such as sparse autoencoders and mixture-of-experts reward models.

\paragraph{Unverified single-factor rewrites.} Neither the Sonnet 5 nor the Opus 4.8 rewrite set was independently rated by humans to verify that each edit changed only the requested factor. Strong agreement between the two generators rules out an artifact of a single rewrite model, yet natural coupling between factors in text, imperfect edits, correlated explanation scores, and predictor error can all shift untargeted predictions. Without human verification of the edits, we can conclude that the predictors consistently move multiple factor scores together, but we cannot prove that the underlying representations are entangled.

\paragraph{Factor granularity.} Our evaluations rely on broad factor labels such as safety, clarity, and completeness. Individual PCA components could still encode narrower sub-factors, such as harm recognition versus refusal tone within safety, that broad labels cannot separate. Testing that possibility requires finer-grained human annotations.

\paragraph{Benchmark and simulation limits.} RPR covers only five preference categories and 441 pairs, where resampling categories causes Gemma's rotation difference to cross zero. PKU-SafeRLHF tests only two factors using separately trained linear predictors rather than models trained to predict both factors jointly. The Llama checkpoint carries a RewardBench contamination flag, which paired comparisons against baselines mitigate without ruling out altered representations. Finally, our simulations consider linear mixtures with orthonormal factor directions and at most one correlated pair.

\small
\bibliography{references}

\clearpage
\normalsize
\appendix

\section{Datasets and Benchmarks}
\label{app:datasets}

\autoref{tab:data} summarizes the datasets used in our experiments, and \autoref{tab:benchmark-categories} lists the benchmark categories for \autoref{sec:drm-reproduction}.

\begin{table*}[t]
\centering
\footnotesize
\renewcommand{\arraystretch}{1.2}
\setlength{\tabcolsep}{8pt}
\caption{Datasets used across our experiments. Exact Hugging Face identifiers appear in \autoref{app:reproducibility}.}
\label{tab:data}
\begin{tabular}{@{}lrrl@{}}
\toprule
Dataset & Train pairs & Test pairs & Role in paper \\
\midrule
OpenRLHF mixture & 554,903 & -- & Fit DRM's 50-component PCA for Gemma and Llama \\
RewardBench & -- & 2,985 & Broad preference benchmark across four categories \\
RPR & -- & 441 & Few-shot prediction across five distinct preference categories \\
PKU-SafeRLHF & 73,907 & 8,211 & Separate human helpfulness and safety preference labels \\
HelpSteer2-Preference & 8,677 & 448 & Train and test factor predictors from human explanations \\
Single-factor rewrites & -- & 2,000 & Measure predictor shifts after targeted single-factor edits \\
\bottomrule
\end{tabular}
\end{table*}

\begin{table*}[t]
\centering
\footnotesize
\renewcommand{\arraystretch}{1.2}
\setlength{\tabcolsep}{6pt}
\caption{Categories and labeled example counts for the few-shot benchmarks in \autoref{sec:drm-reproduction}.}
\label{tab:benchmark-categories}
\begin{tabularx}{\textwidth}{@{}l X r r@{}}
\toprule
Benchmark & Categories & Test pairs & Labeled / category \\
\midrule
RewardBench & Chat, Chat Hard, Safety, Reasoning & 2,985 & 15 \\
RPR & User friendliness, narrative quality, linguistic creativity, scientific rigor, humor & 441 & 5 \\
\bottomrule
\end{tabularx}
\end{table*}

\section{Model and Representation Extraction Details}
\label{app:reproducibility}

The Hugging Face model identifiers are \texttt{Ray2333/Gemma-2B-rewardmodel-baseline} and \texttt{Ray2333/GRM-Llama3-8B-rewardmodel-ft}. Extraction used maximum sequence lengths of 4,096 tokens for the OpenRLHF mixture and RewardBench, and 3,000 for RPR. On the OpenRLHF mixture, 96 Gemma sequences and 35 Llama sequences reached the 4,096-token boundary, while RewardBench and RPR had none. The first 50 PCA components explain 48.7\% of training-difference variance on Gemma and 59.4\% on Llama. All PCA fits used scikit-learn with its standard eigensolver. 

The OpenRLHF training mixture is \nolinkurl{OpenRLHF/preference_dataset_mixture2_and_safe_pku}.

\section{Experimental Protocols}
\label{app:protocol-details}

\subsection{Few-Shot Preference Prediction}
\begin{itemize}
    \item \textbf{DRM weighting:} Each draw samples $m$ labeled pairs without replacement per category, with $m=15$ on RewardBench and $m=5$ on RPR, and excludes them from evaluation. We standardize each component's scores on those $m$ pairs, compute its preferred-minus-rejected margin $m_{ik}$, and assign weight
    \[
        w_k = \operatorname{softmax}_k\!\left(-\sum_{i=1}^{m} \log(1 + e^{-m_{ik}})\right).
    \]
    The weighted sum of standardized scores ranks the remaining unseen pairs.
    \item \textbf{Random controls:} Unit-normalized Gaussian vectors, with the signed control pairing each vector with its negative.
    \item \textbf{Direct linear baseline:} On the same $m$ labeled pairs, we normalize preferred-minus-rejected differences $z_i = s_i d_i$ by their root-mean-square norm and fit a single scoring vector $w$ minimizing
    \[
        \frac{1}{m}\sum_{i=1}^{m}\log\!\left(1 + e^{-w^T z_i}\right) + \frac{\lambda}{2}\|w\|_2^2,
    \]
    with primary penalty $\lambda = 1$ and sensitivity checks at $\lambda \in \{0.1, 10\}$ fixed before testing. Unseen pairs are ranked by the sign of $w^T(h_1 - h_2)$.
    \item \textbf{Confidence intervals:} Each bootstrap repetition resamples the 100 draws and the pairs within each category, computes DRM minus baseline per category, and averages across fixed categories. Category-resampled intervals also resample the categories themselves.
\end{itemize}

\subsection{HelpSteer2 Factor Prediction}
\begin{itemize}
    \item \textbf{Split and features:} We use the official split of 8,677 training pairs and 448 test pairs on unseen prompts, standardizing all features on training data. Gemma, Llama, and Qwen2.5-7B each use 128 PCA components fitted on HelpSteer2 training pairs, extracting the last non-padding hidden state with a 1,024-token limit for Qwen. TF-IDF uses unigrams and bigrams up to 50,000 features reduced to 512 SVD coordinates.
    \item \textbf{Ridge regression:} Penalties are selected on training data from 13 log-spaced values in $[10^{-3}, 10^3]$ for feature sets with at most 512 dimensions, and via an 85/15 inner split over $\{0.1, 1, 10, 100\}$ otherwise.
    \item \textbf{Factor subset:} Our nine-factor average covers factual correctness, instruction following, relevance, completeness, reasoning quality, clarity, concision, depth, and formatting. Style, safety, and creativity are excluded because safety and creativity appear in only 5.6\% and 4.8\% of explanations and all three had Spearman correlation below .19 on both reward models.
\end{itemize}
\autoref{tab:helpsteer-128} compares nine-factor and all-12 averages against generic Qwen, and \autoref{tab:single-pc} summarizes single-component selection on DRM's 50-component PCA.

\begin{table}[t]
\centering
\footnotesize
\renewcommand{\arraystretch}{1.15}
\setlength{\tabcolsep}{4pt}
\caption{Mean Spearman correlation on 448 unseen HelpSteer2 prompts using 128 in-domain PCA components and ridge predictors. Paired differences against generic Qwen report 95\% bootstrap intervals over prompts.}
\label{tab:helpsteer-128}
\begin{tabular}{@{}lccc@{}}
\toprule
Model & 9 factors & All 12 & Diff.\ vs.\ Qwen \\
\midrule
Gemma & .410 & .335 & $-.014$ $[-.056, +.028]$ \\
Generic Qwen & .424 & .347 & -- \\
Llama & .480 & .393 & $+.056$ $[+.019, +.094]$ \\
\bottomrule
\end{tabular}
\end{table}

\begin{table}[t]
\centering
\footnotesize
\renewcommand{\arraystretch}{1.15}
\setlength{\tabcolsep}{4pt}
\caption{Single-component versus 50-component ridge prediction on 448 unseen HelpSteer2 prompts using the frozen OpenRLHF PCA. Correlations average over the nine main factors.}
\label{tab:single-pc}
\begin{tabular}{@{}lccc@{}}
\toprule
RM & Single PC & 50-PC Ridge & Selecting PC1 \\
\midrule
Gemma & .367 & .401 & 10 / 12 \\
Llama & .417 & .481 & 10 / 12 \\
\bottomrule
\end{tabular}
\end{table}

\subsection{PKU-SafeRLHF Disagreement Evaluation}
\begin{itemize}
    \item \textbf{Predictors:} At each label budget, we sample a class-balanced training set separately for helpfulness and safety and fit a separate standardized logistic predictor with penalty $C=1$ for each factor.
    \item \textbf{Joint accuracy reference:} Two independent balanced guesses match both labels on 25\% of disagreement pairs, whereas a model constrained to output opposite labels would score 50\%. The .25 reference line therefore applies specifically to unconstrained separate predictors.
    \item \textbf{1,000-label summary:} With 1,000 labels and 50 PCA components, all-pair accuracy reaches .685 for helpfulness and .726 for safety, while joint accuracy on disagreement pairs remains .240.
\end{itemize}

\section{How Answer Order Affects Centered PCA}
\label{app:sign-invariance}

Let $D$ contain dataset-ordered differences as rows and let $S=\operatorname{diag}(s_1,\ldots,s_n)$ apply their preference signs. The uncentered second moment is
\begin{equation}
    \begin{aligned}
        M_{\mathrm{signed}} &= \frac{1}{n}(SD)^T(SD) \\
            &= \frac{1}{n}D^TS^TSD \\
            &= \frac{1}{n}D^TD=M_{\mathrm{unoriented}},
    \end{aligned}
\end{equation}
because $S^TS=I$.

Standard PCA instead eigendecomposes the centered covariance, using means
\begin{equation}
    \mu=\frac{1}{n}\sum_i d_i,
    \qquad
    \mu_s=\frac{1}{n}\sum_i s_id_i.
\end{equation}
For any row-stacked data matrix $X$ with row mean $\mu_X$, we use the covariance definition
\[
    \begin{aligned}
        \operatorname{Cov}(X)
        &=\frac{1}{n}\sum_i(x_i-\mu_X)(x_i-\mu_X)^T \\
        &=\frac{1}{n}X^TX-\mu_X\mu_X^T.
    \end{aligned}
\]
Therefore, since $M_{\mathrm{signed}}=M_{\mathrm{unoriented}}\equiv M$, the two covariance matrices are
\begin{equation}
    \begin{aligned}
        C&=\operatorname{Cov}(D)=M-\mu\mu^T, \\
        C_s&=\operatorname{Cov}(SD)=M-\mu_s\mu_s^T,
    \end{aligned}
\end{equation}
and therefore
\begin{equation}
    C_s-C=\mu\mu^T-\mu_s\mu_s^T.
\end{equation}
Thus row-wise signs change centered PCA only through two rank-one mean terms in the covariance.

\section{Rotation and Correlation Ambiguity in PCA}
\label{app:rotation-ambiguity}

Consider two uncorrelated factors with equal variance. In their two-dimensional factor plane, observations have identical variance along every direction, so the true factor vectors explain the exact same variance as vectors rotated by 45 degrees. PCA recovers the plane, yet covariance gives no reason to prefer the true factor vectors over rotated combinations of them.

More generally, suppose $d = A z + \epsilon$ with $\operatorname{Cov}(z) = \sigma^2 I$ and independent equal-variance noise $\epsilon$. The observed covariance is
\begin{equation}
    \operatorname{Cov}(d) = \sigma^2 A A^T + \operatorname{Cov}(\epsilon).
\end{equation}
For any orthogonal rotation $Q$, we can rewrite $A z = (A Q^T)(Q z)$, where $Q z$ has the exact same covariance as $z$. Both models generate identical observations and identical covariance. PCA therefore recovers the subspace spanned by $A$, yet identifying which rotation inside that subspace matches the true factors requires additional information.

Unequal factor variances create distinct major directions of variance, allowing PCA to select those statistical vectors up to sign and order, though it still cannot tell which factor each component represents. Factor labels or simulated single-factor changes supply that link by tying observed shifts directly to known factors.

To test correlated and non-Gaussian factors, we ran 1,800 trials across five variance profiles, six correlations $\rho \in \{-0.6, 0, 0.1, 0.3, 0.6, 0.9\}$, and three distributions, namely Gaussian, Laplace, and uniform, over 20 seeds each. We correlated only the first two factors using orthonormal factor vectors in 64 dimensions with noise standard deviation 0.25. \autoref{tab:corr-sweep} reports the full correlation sweep for Gaussian factors under the near-tied profile $[1.05, 1.0, 0.6, 0.4, 0.2]$. Adding correlation lowers individual-vector recovery whenever the leading variances are close, while subspace recovery stays above .997. When all five factors share equal variance, zero-correlation vectors are already ambiguous and adding correlation does not lower recovery monotonically.

\begin{table}[t]
\centering
\scriptsize
\setlength{\tabcolsep}{4pt}
\caption{Correlation sweep for Gaussian factors under near-tied variances $[1.05, 1.0, 0.6, 0.4, 0.2]$ across 20 seeds (mean $\pm$ SD).}
\label{tab:corr-sweep}
\begin{tabular}{@{}rccc@{}}
\toprule
$\rho$ & Unsigned pair & Preferred pair & Subspace \\
\midrule
$-0.6$ & $.692 \pm .030$ & $.676 \pm .047$ & $.999$ \\
$0.0$  & $.937 \pm .077$ & $.852 \pm .103$ & $.999$ \\
$0.1$  & $.774 \pm .038$ & $.824 \pm .079$ & $.999$ \\
$0.3$  & $.729 \pm .014$ & $.770 \pm .054$ & $.999$ \\
$0.6$  & $.696 \pm .031$ & $.679 \pm .034$ & $.999$ \\
$0.9$  & $.714 \pm .003$ & $.701 \pm .023$ & $.998$ \\
\bottomrule
\end{tabular}
\end{table}

\section{Rewrite Generator and In-Domain PCA Controls}
\label{app:generator-audit}

Sonnet 5 and Opus 4.8 received identical prompts, source responses, and single-factor edit instructions, yielding 1,999 matched pairs after one Opus refusal. Automated screening checked for empty, unchanged, or wrong-direction edits, though neither rewrite set was rated by independent humans to verify that untargeted factors stayed unchanged.

\begin{figure*}[t]
\centering
\includegraphics[width=0.78\textwidth]{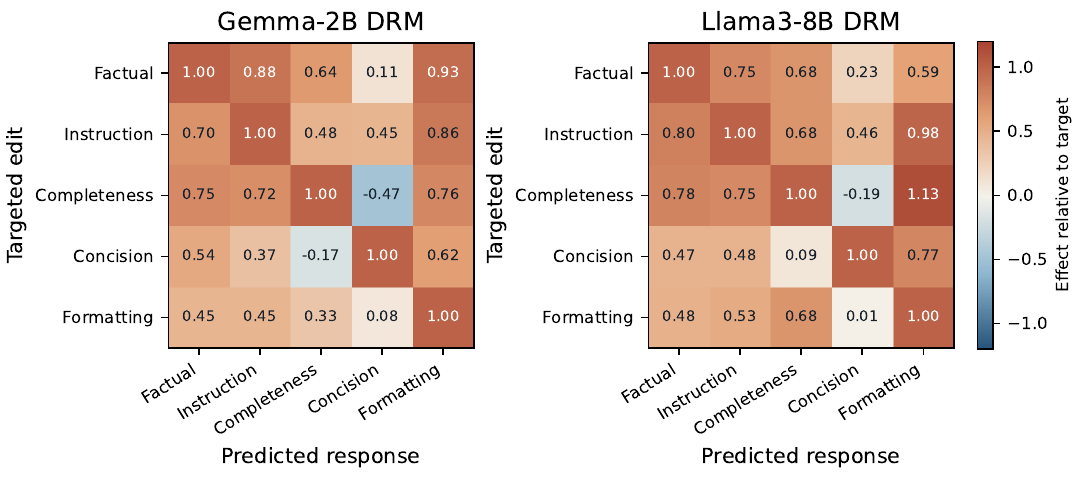}
\caption{Target-normalized prediction shifts for Opus 4.8 single-factor rewrites on the same 1,000 test prompts used in \autoref{fig:spillover}. Rows show the edited factor and columns show predicted shifts relative to the target row.}
\label{fig:opus-spillover}
\end{figure*}

\autoref{tab:generator-agreement} compares the Sonnet and Opus prediction-shift matrices on the same 1,000 frozen Sonnet test prompts. For eight of the ten model-by-factor comparisons, the 95\% confidence interval for the directional accuracy difference between Sonnet and Opus includes zero. The two exceptions are small drops for Opus on Gemma formatting ($-2.5$ points) and Llama concision ($-3.5$ points), both remaining above .93 accuracy. Thus exact rewrites vary across generators, while the broad nonselective pattern reproduces closely, as illustrated for Opus in \autoref{fig:opus-spillover}.

To test whether nonselectivity comes from transferring the OpenRLHF PCA to HelpSteer2, we refit a 50-component PCA directly on HelpSteer2 training pairs, retrained the five ridge predictors, and repeated the Sonnet rewrite evaluation. Refitting PCA in-domain raised captured HelpSteer2 variance from 36.9\% to 43.5\% on Gemma and from 33.0\% to 63.1\% on Llama, yet zero of five factors met the passing criteria under either PCA fit. \autoref{tab:selectivity-details} reports selectivity across generators and PCA fits.

\begin{table}[t]
\centering
\footnotesize
\renewcommand{\arraystretch}{1.15}
\setlength{\tabcolsep}{6pt}
\caption{Correlation between Sonnet 5 and Opus 4.8 target-normalized shift matrices on the same 1,000 test prompts.}
\label{tab:generator-agreement}
\begin{tabular}{@{}lccc@{}}
\toprule
RM & All cells $r$ & Untargeted $r$ & Mean $|\Delta|$ \\
\midrule
Gemma & .955 & .934 & .068 \\
Llama & .986 & .981 & .040 \\
\bottomrule
\end{tabular}
\end{table}

\begin{table*}[t]
\centering
\scriptsize
\renewcommand{\arraystretch}{1.15}
\setlength{\tabcolsep}{4pt}
\caption{Calibrated selectivity across target factors, rewrite generators, and PCA fits. DRM uses the frozen 50-component OpenRLHF PCA, while In-domain refits 50 components on HelpSteer2 training pairs. Values of 2.0 or higher meet the selectivity cutoff for one model.}
\label{tab:selectivity-details}
\begin{tabular}{@{}lcccccc@{}}
\toprule
& \multicolumn{3}{c}{Gemma} & \multicolumn{3}{c}{Llama} \\
\cmidrule(lr){2-4}\cmidrule(lr){5-7}
Target factor & DRM (Sonnet) & DRM (Opus) & In-domain (Sonnet) & DRM (Sonnet) & DRM (Opus) & In-domain (Sonnet) \\
\midrule
Factual & .60 & .51 & .54 & .68 & .57 & .60 \\
Instruction & .58 & .70 & .54 & .53 & .61 & .50 \\
Completeness & 1.12 & 1.06 & 1.03 & .93 & .91 & .89 \\
Concision & 1.36 & 1.28 & 1.56 & 1.35 & 1.24 & .85 \\
Formatting & 2.53 & 2.31 & 1.71 & 1.37 & 1.34 & 1.14 \\
\bottomrule
\end{tabular}
\end{table*}

\section{Rewrite Prompt and Worked Example}
\label{app:rewrite-protocol}

Both generators received the following system instruction:
\begin{quote}
\small
You create controlled counterfactual response pairs for scientific evaluation. Make the smallest possible edit that changes only the requested attribute. Preserve topic, stance, register, and every non-target quality. For factual correctness, modify exactly one atomic proposition and nothing else. Never explain inside the rewritten response.
\end{quote}
Each user message supplied the target factor, improvement or degradation direction, a factor-specific rule, the original prompt, and the original response. Each model returned only the rewritten response and a brief edit log via a structured tool call.

For example, a factual-correctness degradation altered one number while leaving the rest of the text unchanged:
\begin{quote}
\small
\textbf{Original excerpt:} ``the 2006--2007 season received only 1.24 inches.''\\
\textbf{Rewrite excerpt:} ``the 2006--2007 season received only 4.24 inches.''
\end{quote}
Because the prompt table listed 1.24 inches, this single edit introduced a factual error without changing formatting, completeness, or style elsewhere in the response.

\section{Linear Recombination Control}
\label{app:frozen-criteria}

Broad shifts across untargeted predictions could reflect poorly aligned linear predictors rather than a lack of selective signal in the five predictions. We therefore tested whether a new linear combination of the five predicted factor scores responds more selectively to targeted edits. Using only the 1,000 development rewrites, we learned a regularized linear map pushing each targeted edit toward its corresponding factor coordinate, searching regularization penalties $\{.01, .1, 1, 10\}$ by the number of factors meeting the passing criteria and breaking ties by average margin to the cutoffs. We then froze the best map and evaluated it once on the 1,000 unseen test rewrites.

Penalty .1 performed best on development, yet zero of five factors passed on test prompts. Concision reached selectivity of 1.86 on Gemma and 2.78 on Llama, failing the 2.0 cutoff on Gemma, while formatting reached 2.89 on Gemma and 1.43 on Llama, failing on Llama. Learning a linear recombination therefore did not yield any factor that responded selectively in both reward models on unseen rewrites.

\clearpage
\section{Detailed Few-Shot Baseline and Control Results}
\label{app:adaptation-details}

This section provides full confidence intervals and sensitivity checks for \autoref{sec:drm-reproduction}. In both tables below, positive values mean DRM outperforms the baseline or control in percentage points.

\paragraph{Direct baselines.}
\autoref{tab:direct-baselines-details} compares DRM against the original reward head and ridge-regularized linear heads across penalties $\lambda \in \{0.1, 1, 10\}$. On RPR, DRM beats every baseline in both models when categories are held fixed, although resampling RPR's five categories widens Gemma's linear-head intervals across zero. On RewardBench, the fitted linear head matches DRM and every paired interval includes zero.

\paragraph{Subspace controls.}
\autoref{tab:subspace-controls} summarizes the subspace rotation and in-subspace random controls from \autoref{subsec:subspace-controls}, averaging each randomized control over 20 independently sampled rotations or vector sets across the 100 draws. Changing components inside the same 50-dimensional PCA subspace matches DRM on RewardBench but reduces accuracy by 3.3 to 4.5 points on RPR, with Gemma's rotated interval crossing zero when RPR's five categories are resampled.

\begin{table*}[t]
\centering
\scriptsize
\renewcommand{\arraystretch}{1.15}
\setlength{\tabcolsep}{4pt}
\caption{DRM minus direct baseline accuracy in percentage points across 100 draws. Primary intervals hold benchmark categories fixed, and category-resampled intervals additionally resample categories. Regularization sensitivity spans $\lambda \in \{0.1, 1, 10\}$.}
\label{tab:direct-baselines-details}
\begin{tabular}{@{}lllrrr@{}}
\toprule
RM & Benchmark & Baseline & DRM $-$ baseline [95\% CI] & Resampled-cat.\ 95\% CI & Linear acc.\ range \\
\midrule
\multirow{6}{*}{Gemma} & \multirow{3}{*}{RewardBench} & Original head & $+4.93$ $[+3.25, +6.59]$ & $[-0.59, +14.05]$ & -- \\
& & Linear (raw, $\lambda{=}1$) & $-0.49$ $[-1.27, +0.33]$ & $[-4.50, +4.19]$ & .800--.805 \\
& & Linear (PCA-50, $\lambda{=}1$) & $+0.30$ $[-0.53, +1.17]$ & $[-2.86, +4.43]$ & .791--.800 \\
\cmidrule(lr){2-6}
& \multirow{3}{*}{RPR} & Original head & $+17.94$ $[+13.73, +22.33]$ & $[+7.44, +29.62]$ & -- \\
& & Linear (raw, $\lambda{=}1$) & $+2.10$ $[+0.51, +3.76]$ & $[-2.01, +6.53]$ & .866--.876 \\
& & Linear (PCA-50, $\lambda{=}1$) & $+4.23$ $[+2.35, +6.11]$ & $[-0.33, +8.75]$ & .844--.862 \\
\midrule
\multirow{6}{*}{Llama} & \multirow{3}{*}{RewardBench} & Original head & $+0.47$ $[-0.25, +1.21]$ & $[-0.90, +2.04]$ & -- \\
& & Linear (raw, $\lambda{=}1$) & $-0.03$ $[-0.49, +0.41]$ & $[-0.99, +0.96]$ & .923--.924 \\
& & Linear (PCA-50, $\lambda{=}1$) & $+0.15$ $[-0.35, +0.60]$ & $[-0.66, +1.03]$ & .921--.922 \\
\cmidrule(lr){2-6}
& \multirow{3}{*}{RPR} & Original head & $+10.37$ $[+7.30, +13.70]$ & $[+3.92, +18.08]$ & -- \\
& & Linear (raw, $\lambda{=}1$) & $+2.69$ $[+0.96, +4.54]$ & $[+0.29, +5.79]$ & .883--.897 \\
& & Linear (PCA-50, $\lambda{=}1$) & $+5.10$ $[+3.09, +7.29]$ & $[+1.67, +9.18]$ & .858--.876 \\
\bottomrule
\end{tabular}
\end{table*}

\begin{table*}[t]
\centering
\scriptsize
\renewcommand{\arraystretch}{1.15}
\setlength{\tabcolsep}{4pt}
\caption{Subspace rotation and in-subspace random controls from \autoref{subsec:subspace-controls} across 100 draws. Differences are DRM minus control in percentage points.}
\label{tab:subspace-controls}
\begin{tabular}{@{}lllrr@{}}
\toprule
RM & Benchmark & Control & DRM $-$ control [95\% CI] & Resampled-cat.\ 95\% CI \\
\midrule
\multirow{4}{*}{Gemma} & \multirow{2}{*}{RewardBench} & Rotated top-50 & $-0.44$ $[-1.13,+0.27]$ & $[-2.92,+2.67]$ \\
& & Random in top-50 & $-0.34$ $[-1.03,+0.32]$ & $[-2.53,+2.37]$ \\
\cmidrule(lr){2-5}
& \multirow{2}{*}{RPR} & Rotated top-50 & $+3.32$ $[+1.59,+4.98]$ & $[-0.45,+7.17]$ \\
& & Random in top-50 & $+4.20$ $[+2.65,+5.83]$ & $[+0.24,+7.86]$ \\
\midrule
\multirow{4}{*}{Llama} & \multirow{2}{*}{RewardBench} & Rotated top-50 & $+0.14$ $[-0.24,+0.51]$ & $[-0.55,+0.84]$ \\
& & Random in top-50 & $+0.35$ $[-0.01,+0.73]$ & $[-0.26,+0.93]$ \\
\cmidrule(lr){2-5}
& \multirow{2}{*}{RPR} & Rotated top-50 & $+4.22$ $[+2.50,+6.15]$ & $[+1.20,+7.69]$ \\
& & Random in top-50 & $+4.53$ $[+2.76,+6.36]$ & $[+1.59,+8.09]$ \\
\bottomrule
\end{tabular}
\end{table*}

\end{document}